%% file: main.tex
\documentclass{article}
\usepackage{iclr2027_conference}
\usepackage{libertinus} 
\iclrfinalcopy 

\input{math_commands.tex}

\makeatletter
\def\section{\@startsection{section}{1}{\z@}{-2.0ex plus -0.5ex minus -.2ex}{1.2ex plus 0.3ex minus .2ex}{\large\bfseries\raggedright}}
\def\subsection{\@startsection{subsection}{2}{\z@}{-1.8ex plus -0.5ex minus -.2ex}{0.8ex plus .2ex}{\normalsize\bfseries\raggedright}}
\def\subsubsection{\@startsection{subsubsection}{3}{\z@}{-1.5ex plus -0.5ex minus -.2ex}{0.5ex plus .2ex}{\normalsize\bfseries\raggedright}}
\def\@maketitle{\vbox{\hsize\textwidth
  {\LARGE\bfseries\raggedright \@title\par}\vskip 0.15in
  \noindent\begin{tabular}[t]{@{}l}\@author\end{tabular}\hfill
  \begin{tabular}[t]{@{}r}\href{https://github.com/MIKE-TYCOOON/dejavu_ai_meter}{{\Large\color{black}\faGithub}\hspace{0.4em}\raisebox{0.15ex}{\small\color{black}\texttt{dejavu\_ai\_meter}}}\end{tabular}\par
  \vskip 0.25in minus 0.1in}}
\renewenvironment{abstract}{\noindent{\large\bfseries Abstract}\par\vspace{0.6ex}\noindent\ignorespaces}{\par}
\makeatother

\usepackage[utf8]{inputenc}
\usepackage[T1]{fontenc}
\usepackage{amsmath,amssymb}
\usepackage{graphicx}
\usepackage{booktabs}
\usepackage{multirow}
\usepackage{microtype}
\usepackage[table]{xcolor}
\usepackage{tcolorbox}
\usepackage{enumitem}
\usepackage{caption}
\usepackage{wrapfig}
\usepackage{fontawesome5} 

\definecolor{hcblue}{HTML}{257DE0}   
\definecolor{mforange}{HTML}{F47230} 
\definecolor{detgray}{HTML}{8A8A8A}  
\definecolor{linkblue}{HTML}{1757AC} 
\definecolor{boxbg}{HTML}{EEF5FD}    
\definecolor{rowgray}{HTML}{F5F5F5}  

\usepackage[colorlinks=true,linkcolor=linkblue,citecolor=linkblue,urlcolor=linkblue,pdfborder={0 0 0}]{hyperref}
\usepackage{url}
\usepackage[capitalise,noabbrev]{cleveref}

\setlist{nosep,leftmargin=*}
\newtcolorbox{takeawaybox}{colback=boxbg,colframe=hcblue,boxrule=0pt,leftrule=2.5pt,
  arc=0pt,outer arc=0pt,left=6pt,right=6pt,top=4pt,bottom=4pt,before skip=6pt,after skip=4pt,fontupper=\small}
\newcommand{\takeaway}[1]{\begin{takeawaybox}\textbf{\color{hcblue}Takeaway.} #1\end{takeawaybox}}

\newcommand{\meter}{\textsc{AI-meter}}
\newcommand{\dgap}{$\Delta$gap}

\title{Measuring AI Text in Training Data \\ Without a Detector: The Déjà Vu Method}

\author{Misha Lyashenko \quad Danyl Yarmolenko \\
Università della Svizzera italiana (USI), Lugano, Switzerland \\
{\small\texttt{\{misha.lyashenko, danyl.yarmolenko\}@usi.ch}}
}

\begin{document}

\maketitle
\fancyhead[L]{Preprint.}

\noindent
\begin{minipage}[t]{0.65\linewidth}
\vspace{0pt}
\begin{abstract}
The share of LLM-generated text on the web is growing, and this text ends up in the training data of new models. Yet we cannot measure this percentage reliably: detectors classify one document at a time, need a threshold, and make mistakes. This leaves open how much AI text a corpus contains and how it changes the models trained on it. We propose the déjà vu method, which measures the share of AI text using the trained model itself instead of a detector. We continue pretraining the same model on web crawls from 2021 and 2025 and compare how well each version predicts paired human and ChatGPT answers to the same questions. After the 2025 crawl, the model predicts ChatGPT text better while human text barely changes (+0.02--0.03 bits per byte on HC3 and M4). The effect grows with the share of 2025 data, holds across seeds and model sizes, and is not explained by genre shifts. Calibrating this shift turns it into a meter: hidden shares of 5\% and 20\% are recovered as 6.0\% and 20.7\%. Applied to FineWeb snapshots of Common Crawl, the meter estimates 0.2\% AI text in 2022, 1.9\% in 2023, 9.0\% in 2024, and 12.4\% in 2025, in line with the Binoculars detector.
\end{abstract}
\end{minipage}\hfill
\begin{minipage}[t]{0.31\linewidth}
\vspace{0pt}
\centering
\includegraphics[width=\linewidth]{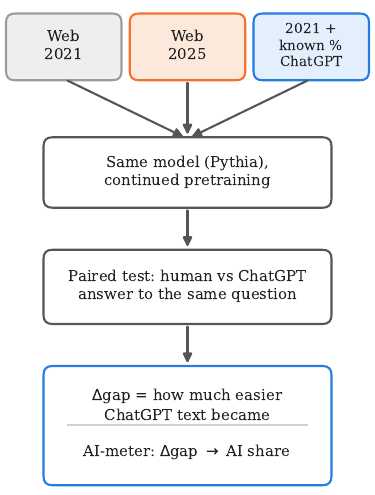}
\captionof{figure}{How the method works. Only the crawl date of the training text changes; the calibration arm adds known amounts of ChatGPT text.}
\label{fig:teaser}
\end{minipage}
\vspace{2mm}

\section{Introduction}
\label{sec:intro}
Many people now write with the help of large language models (LLMs), and this text is published on the web. The web is also the main source of pretraining data, so new models are more and more often trained on the output of older ones. The amount of such text is already large. \citet{russell2026aitoken} label documents with the Pangram detector and estimate that 10.1\% of filtered web text was AI-generated in June 2024 and 16.1\% in June 2025.

\paragraph{Why this matters.} Training on model-generated text changes the model. When models are trained recursively on their own outputs, rare parts of the distribution disappear and quality degrades \citep{shumailov2024collapse}. This collapse is weaker when real data is kept and accumulated \citep{gerstgrasser2024collapse}, and filtering out machine text with a detector also helps \citep{drayson2025mgt}. There is also a measurement problem. Models trained on AI text find AI text easier, so a falling loss can partly reflect familiarity rather than better language modeling. \citet{hofmann2026dejavu} raises this concern for published pretraining-loss curves and tests it in a controlled image experiment. \citet{russell2026aitoken} show that at a 22.3\% share of AI text, validation sets that mix human and AI text hide the harm to human text in 95.5\% of harmful runs.

\paragraph{How the share is measured today.} Current estimates come from detectors. A detector scores one document at a time and needs a threshold, and its errors depend on the domain and on the generator. Trained detectors such as Pangram \citep{emi2024pangram} also need labeled data and updates for new generators. Word-frequency estimates \citep{liang2024reviews} avoid per-document decisions, but human writing itself drifts toward LLM vocabulary \citep{yakura2024spoken}. None of these methods directly answers the question that matters for pretraining: how much will this corpus shift a model trained on it?

\paragraph{Our idea.} We use the model itself as the measuring instrument. We take one pretrained model and continue pretraining copies of it on web crawls that differ mainly in their crawl date: a crawl from 2021, before ChatGPT, and a crawl from 2025. We then measure how well each copy predicts paired texts, a human answer and a ChatGPT answer to the same question. No detector is used at any step: the AI label comes from the crawl date on the training side and from the dataset on the evaluation side. If the 2025 crawl contains AI text, the model should find ChatGPT answers more familiar, which we call the \emph{déjà vu} effect. By mixing known amounts of ChatGPT text into the 2021 crawl, we turn the size of this effect into an estimate of the AI share of any corpus, measured at the level of the whole corpus rather than per document.

\paragraph{How we differ.} \citet{russell2026aitoken} train models from scratch on mixtures whose AI labels come from a detector. We use existing models, natural crawls without labels, and paired evaluation, and we solve the inverse problem of estimating the share from the shift. \citet{hofmann2026dejavu} states the familiarity hypothesis for loss curves but tests it on images. We test it on real language models and real web text.

\paragraph{Contributions.}
\begin{itemize}
  \item \textbf{A detector-free design.} Continued pretraining of the same model on crawls that differ only in date, evaluated on paired human and ChatGPT texts (HC3 and M4).
  \item \textbf{The déjà vu effect.} After the 2025 crawl, ChatGPT text becomes easier for the model while human text barely changes (+0.02--0.03 bits per byte). The effect holds for two model sizes, two seeds, and two evaluation sets, grows with the share of 2025 data, and remains after matching the genre mix of the two crawls.
  \item \textbf{The \meter.} A calibration curve turns the effect into an estimate of the AI share. In a blind test, hidden shares of 2\%, 5\%, 15\%, and 20\% are all recovered within 80\% intervals. On text from Llama-3, which was not used for calibration, 5\% and 15\% are read as 8.8\% and 13.3\%.
  \item \textbf{Common Crawl over time.} The meter estimates 0.2\% AI text in 2022, 1.9\% in 2023, 9.0\% in 2024, and 12.4\% in 2025, following the same trend as the Binoculars detector.
\end{itemize}

\section{Related Work}
\label{sec:related}
\paragraph{Training on generated data.} Training on the outputs of models can harm the next models: they lose rare parts of the distribution, quality, and diversity \citep{shumailov2024collapse,alemohammad2024mad,dohmatob2024tails}, and language models fine-tuned on their own text produce less diverse text \citep{briesch2023selfconsuming,guo2023diversity}. Collapse is not inevitable. Training stays stable when real data is accumulated and its share is large enough \citep{gerstgrasser2024collapse,kazdan2024collapse,bertrand2023stability,seddik2024howbad}. So the outcome depends on the share of synthetic data. Current estimates suggest that this share is growing (\cref{sec:intro}), and LLMs already help write a sizable part of press releases, consumer complaints, and other texts \citep{liang2025society}. At the same time, less new human data is available: websites restrict access for crawlers \citep{longpre2024consent}, and the stock of public human text is projected to be used up between 2026 and 2032 \citep{villalobos2022rundata}. All these estimates of the AI share come from detectors or word frequencies.

\paragraph{Detecting AI text.} Zero-shot detectors compare the predictions of language models on a text, as in Binoculars \citep{hans2024binoculars}, and their quality depends on the scoring model \citep{mireshghallah2023smaller}. Trained detectors, such as Pangram used by \citet{russell2026aitoken}, learn from labeled examples. Both kinds score each document separately and need a threshold. They make mistakes on human text, for example by labeling writing of non-native English speakers as AI-generated \citep{liang2023biased}, and their accuracy drops on new domains and new generators \citep{wang2024m4}.

\paragraph{Measuring AI share in corpora.} The AI share of large corpora has already been estimated over time. \citet{russell2026aitoken} run the Pangram detector on web crawls and find growth from less than 0.1\% in 2021 to 27.5\% in June 2026. \citet{visokay2026uneven} estimate the share of AI pages in Common Crawl with several detectors and correct their errors statistically. DeGenTWeb aggregates detector decisions over the pages of a website and finds that 20.9\% of websites in Common Crawl are written mostly by machines \citep{he2026degentweb}. \citet{liang2024reviews} estimate the share from word frequencies in the whole corpus, without a decision for each document. However, people themselves start to use ChatGPT vocabulary \citep{yakura2024spoken}, so word frequencies mix AI text with changes in human language. SynthSentry ranks corpora by signs of synthetic data but does not give a percentage \citep{myakala2026synthsentry}. Methods that recover the training data mixture from a trained model or its tokenizer \citep{hayase2024dmi,luo2026llmsurgeon} are closest to our idea, but they look at the model rather than the corpus and do not estimate the AI share. We found no work that estimates the AI share of a corpus from how the corpus changes a model trained on it.

\paragraph{Familiarity and loss.} A language model predicts texts it has seen during training better than other texts. This is the basis of training data extraction \citep{carlini2021extracting} and of membership inference, which tests whether a given text was in the training data \citep{shi2023mink}. For the same reason, test data that leaks into training inflates benchmark scores, even when the texts are rephrased \citep{yang2023rephrased}. \citet{hofmann2026dejavu} moves this idea from single texts to a whole style: if the test data contains outputs of models similar to the trained one, the loss falls simply because of familiarity. Hofmann tests this on images and suggests that this effect explains part of the drop in published pretraining-loss curves. Familiarity also affects how texts are judged: LLM judges give higher scores to text with low perplexity \citep{wataoka2024selfpref}, and neural retrievers rank generated text above human text \citep{dai2023sourcebias}. We test this effect on language models and web text: a model trained on the 2025 web finds ChatGPT text more familiar.

\section{Method}
\label{sec:method}
\subsection{Problem}
Let $\mathcal{H}$ be the distribution of human-written text and $\mathcal{A}$ the distribution of text generated by LLMs. We view a training corpus $C$ as a mixture
\begin{equation}
C \sim (1-p)\,\mathcal{H} + p\,\mathcal{A}, \qquad p \in [0,1],
\label{eq:mix}
\end{equation}
where $p$ is the unknown share of LLM text, counted in tokens. The goal is to estimate $p$ for the corpus as a whole, without per-document labels, without a detector, and without deciding for each document whether a model wrote it.

\subsection{Déjà vu: the model shift as a signal}
\paragraph{Idea.} If $C$ contains LLM text, a model trained on $C$ should become better at predicting LLM text, while human text should change less. We measure this shift.

\paragraph{Training.} We take one pretrained model $M_0$ and continue pretraining copies of it on different corpora. $M_C$ denotes the copy trained on corpus $C$. All copies use the same recipe: the same starting weights, hyperparameters, number of tokens, and seed. Only the data differ. The reference model $M_{\mathrm{ref}}$ is trained on $W_{21}$, a Common Crawl snapshot from 2021. It was collected before ChatGPT, so it contains almost no LLM text.

\paragraph{Paired evaluation.} We use $n$ pairs of texts $(h_i, a_i)$, $i=1,\dots,n$, where $h_i$ is a human answer and $a_i$ is a ChatGPT answer to the same question. The question fixes the topic, so within a pair the texts differ mainly by author. For a text $x$ with tokens $x_1,\dots,x_T$ we compute bits per byte:
\begin{equation}
\mathrm{BPB}_M(x) = \frac{1}{B(x)\ln 2}\sum_{t=1}^{T} -\ln P_M(x_t \mid x_{<t}),
\label{eq:bpb}
\end{equation}
where $P_M(x_t \mid x_{<t})$ is the probability that model $M$ gives to token $x_t$ after the previous tokens (an end-of-document token is placed before the text), and $B(x)$ is the length of $x$ in UTF-8 bytes. BPB is the average number of bits the model needs per byte of text: lower means the text is more familiar to the model. Dividing by bytes rather than tokens makes texts of different length comparable and does not depend on the tokenizer. The gap within a pair is
\begin{equation}
\mathrm{gap}_i(M) = \mathrm{BPB}_M(h_i) - \mathrm{BPB}_M(a_i).
\label{eq:gap}
\end{equation}
A positive gap means that the ChatGPT answer is easier for the model.

\paragraph{The déjà vu effect.} For a corpus $C$, the effect is the mean change of the gap relative to the reference model:
\begin{equation}
\Delta\mathrm{gap}(C) = \frac{1}{n}\sum_{i=1}^{n}\Big[\mathrm{gap}_i(M_C) - \mathrm{gap}_i(M_{\mathrm{ref}})\Big].
\label{eq:dgap}
\end{equation}
By construction $\Delta\mathrm{gap}(W_{21}) = 0$. From \eqref{eq:gap} and \eqref{eq:dgap}, the effect splits into two parts:
\begin{equation}
\Delta\mathrm{gap}(C) = \Delta_h(C) - \Delta_a(C), \qquad
\Delta_h(C) = \frac{1}{n}\sum_{i}\Big[\mathrm{BPB}_{M_C}(h_i) - \mathrm{BPB}_{M_{\mathrm{ref}}}(h_i)\Big],
\label{eq:decomp}
\end{equation}
and $\Delta_a(C)$ is defined in the same way for the answers $a_i$. If $\Delta_a < 0$ and $\Delta_h \approx 0$, the effect comes from ChatGPT text becoming easier, not from human text becoming harder.

\paragraph{Several evaluation sets and seeds.} We use two independent sets of pairs, HC3 and M4, with $n = 900$ pairs each, and $S$ training seeds. The final estimate $\overline{\Delta\mathrm{gap}}(C)$ is the mean of \eqref{eq:dgap} over the two sets and the seeds, with $M_C$ and $M_{\mathrm{ref}}$ trained with the same seed.

\subsection{The \meter: from shift to share}
$\Delta\mathrm{gap}$ shows that a corpus contains LLM text, but not how much. To turn the shift into a share, we build a calibration curve from corpora with a known share.

\paragraph{Calibration.} Let $U$ be a set of ChatGPT answers (we use UltraChat). For shares $p_k \in \{0, 1, 3, 10, 30\}\%$ we build the mixtures
\begin{equation}
C_{p_k} = (1-p_k)\,W_{21} + p_k\,U,
\label{eq:calmix}
\end{equation}
where the share is counted in tokens and documents are kept whole. We train on each mixture with the same recipe and obtain points $d_k = \overline{\Delta\mathrm{gap}}(C_{p_k})$, with $d_0 = 0$. Because of noise, neighboring points can come out of order, so we make them non-decreasing: $\tilde d_k = \max_{j \le k} d_j$.

\paragraph{Shape of the curve.} The effect grows quickly at small shares and more slowly at large ones. When we vary the share of 2025 web data, the dependence fits $\Delta\mathrm{gap} \propto \sqrt{p}$ better than a straight line (\cref{sec:results}). We therefore build the curve $f$ as a piecewise linear function of $\sqrt{p}$ through the points $(\sqrt{p_k}, \tilde d_k)$:
\begin{equation}
f(p) = \tilde d_k + \lambda_k\big(\sqrt{p} - \sqrt{p_k}\big), \qquad
\lambda_k = \frac{\tilde d_{k+1} - \tilde d_k}{\sqrt{p_{k+1}} - \sqrt{p_k}}, \qquad p_k \le p \le p_{k+1}.
\label{eq:curve}
\end{equation}

\paragraph{Inversion.} For a new corpus $C$ we measure $d = \overline{\Delta\mathrm{gap}}(C)$ with the same recipe and find the share at which the curve gives this value:
\begin{equation}
\hat p(C) =
\begin{cases}
0, & d \le 0,\\
f^{-1}(d), & 0 < d \le \tilde d_K,\\
\big(\sqrt{p_K} + (d - \tilde d_K)/\lambda_{K-1}\big)^2, & d > \tilde d_K,
\end{cases}
\label{eq:invert}
\end{equation}
where $K$ is the last calibration point ($p_K = 30\%$). A negative shift means that no LLM text is visible and gives $\hat p = 0$. Above the last point, the curve is extended along its last segment.

\paragraph{Intervals.} The estimate has two sources of uncertainty: which pairs enter the evaluation, and the noise between training runs. We resample pairs with replacement (paired bootstrap, the same pairs for the calibration and for $C$), add Gaussian run noise $\varepsilon \sim \mathcal{N}(0, \sigma^2/S)$ to every $\Delta$gap, where $\sigma$ is the run-to-run standard deviation (\cref{sec:setup}), and invert a rebuilt curve each time. The 10th and 90th percentiles of the resulting $\hat p$ give an 80\% interval (\cref{app:details}). We test the meter blind on mixtures with shares not used for calibration (\cref{sec:results}).

\paragraph{Assumptions.} \textbf{Units.} The meter measures LLM text in units of the text it was calibrated on. In our case this is gpt-3.5 output from UltraChat, so $\hat p$ is a share in \emph{ChatGPT-text equivalents}. We test one other generator in \cref{sec:meter}; a separate calibration for each generator is left open.
\par\textbf{Other differences between corpora.} Crawls from different years also differ in genre; we test this in \cref{sec:results}.
\par\textbf{One recipe.} A calibration is valid only for the recipe it was built with: the model, the number of tokens, and the hyperparameters must be the same for the calibration and for the measured corpus.

\section{Experimental Setup}
\label{sec:setup}
\begin{wraptable}{r}{0.50\linewidth}
\vspace{-3.5mm}
\centering
\small
\setlength{\tabcolsep}{4pt}
\caption{Experiments. All runs use the same recipe within a model size. Token budget is per run.}
\label{tab:experiments}
\begin{tabular}{@{}lccc@{}}
\toprule
Experiment & Model & Tokens & Seeds \\
\midrule
Déjà vu, main & 410M & 20M, 40M & 2 \\
 & 1.4B & 20M & 2 \\
Dose of 2025 web & 410M & 20M & 2 \\
Genre control & 410M & 20M & 2 \\
\meter{} calibration & 410M & 20M & 3 \\
\meter{} blind test & 410M & 20M & 2--3 \\
Llama-3 text (meter) & 410M & 20M & 2 \\
Crawls 2022--2025 & 410M & 20M & 3 \\
\bottomrule
\end{tabular}
\vspace{-2mm}
\end{wraptable}

\paragraph{Models.} We use Pythia-410M and Pythia-1.4B, deduped versions \citep{biderman2023pythia}. They were pretrained on the Pile, which contains data from before 2021, so they have not seen LLM text.

\paragraph{Training corpora.} We use Common Crawl snapshots as processed by FineWeb \citep{penedo2024fineweb}, that is, Common Crawl after cleaning and filtering. Two crawls are from 2021 (CC-MAIN-2021-10 and 2021-43), before ChatGPT. The first is the reference corpus $W_{21}$. The second is a noise control. The 2025 crawl is CC-MAIN-2025-26 (June 2025). For the \meter{} we also use the crawls 2022-49, 2023-50, and 2024-51. The 2022-49 crawl, collected when ChatGPT was released, serves as a natural zero control. As an example of a fully synthetic corpus we use Cosmopedia \citep{benallal2024cosmopedia}, text generated by Mixtral. For calibration we use assistant answers (gpt-3.5) from UltraChat 200k \citep{ding2023ultrachat} longer than 200 characters. Mixtures use whole documents; shares are counted in tokens for the \meter{} and in documents for the dose series.

\paragraph{Evaluation pairs.} HC3 \citep{guo2023hc3}: 900 pairs, 300 each from open\_qa, wiki\_csai, and reddit\_eli5, with ChatGPT answers from December 2022. We keep answers longer than 200 characters and cut them to 1500 characters. M4 \citep{wang2024m4}: 900 pairs, 300 each from arXiv, WikiHow, and Wikipedia, with gpt-3.5-turbo answers from spring 2023. The two sets differ in domain and in ChatGPT version, so the second one is an independent check of the first.

\paragraph{Training recipe.} We follow a standard continued-pretraining recipe (AdamW, cosine schedule, sequences of 1024 tokens, 32k tokens per step), with 20M tokens (610 steps) as the main budget; full hyperparameters are in \cref{app:details}. \Cref{tab:experiments} lists all experiments.

\paragraph{Leakage check.} At most 0.06\% (HC3) and 0.013\% (M4) of the 13-grams (runs of 13 words) of the evaluation texts appear in the training data, and no more in 2025 than in 2021.

\paragraph{Uncertainty.} Intervals for $\Delta$gap are 95\% paired bootstrap intervals over pairs. The run-to-run noise is $\sigma = 0.003$: the gap on the 2021 web has a standard deviation of 0.0028 (HC3) and 0.0030 (M4) over six runs (\cref{tab:app-genre}), in line with the second 2021 crawl and the second seed; the \meter{} uses it as run noise (\cref{app:details}).

\paragraph{Comparison with a detector.} We run Binoculars \citep{hans2024binoculars} (Falcon-7B and Falcon-7B-instruct) on the first 512 tokens of 2000 documents per crawl and correct the share of flagged documents for detector errors, $(\text{flagged} - \mathrm{FPR}_{21})/(\mathrm{TPR} - \mathrm{FPR}_{21})$, with the false positive rate measured on the 2021 web and the true positive rate on UltraChat (\cref{app:binoculars}).

\paragraph{Genre control.} We label every page with the WebOrganizer topic and format classifiers \citep{wettig2025organize} (576 cells) and resample the 2021 web to the 2025 genre mix and the 2025 web to the 2021 genre mix (\cref{app:genre}).

\section{Results}
\label{sec:results}

\subsection{Déjà vu: web text from 2025 makes ChatGPT text easier}
\label{sec:dejavu}

\begin{wraptable}{r}{0.50\linewidth}
\vspace{-4mm}
\centering
\small
\setlength{\tabcolsep}{4pt}
\caption{\textbf{The déjà vu effect.} \dgap{} of the 2025 web relative to the 2021 web, in bits per byte. Noise: the same comparison between two 2021 crawls or two seeds. Intervals are given in the text. --: not run.}
\label{tab:dejavu}
\rowcolors{2}{white}{rowgray}
\begin{tabular}{@{}lccc@{}}
\toprule
Setting & HC3 & M4 & Noise \\
\midrule
410M, 20M tok. & $+0.027$ & $+0.021$ & $\le 0.003$ \\
410M, 40M tok. & $+0.030$ & -- & $0.001$ \\
1.4B, seed 0 & $+0.029$ & -- & $0.008$ \\
1.4B, seed 1 & $+0.034$ & -- & $0.0004$ \\
\bottomrule
\end{tabular}
\vspace{-1mm}
\end{wraptable}

After continued pretraining on the 2025 crawl, the model finds ChatGPT answers easier to predict than after training on the 2021 crawl. \Cref{tab:dejavu} shows that $\Delta$gap is positive in every setting we tried: two model sizes, two seeds, and two independent sets of pairs. For 410M on 20M tokens, the effect is $+0.027$ bits per byte on HC3 (seeds: $+0.022$ and $+0.031$) and $+0.021$ on M4 ($+0.019$ and $+0.024$). For 1.4B it is $+0.029$ [0.028, 0.031] with seed 0 and $+0.034$ [0.033, 0.036] with seed 1 and other data shards. The effect is 4 to more than 10 times larger than the noise between two 2021 crawls or two seeds. On M4 it is positive in all three domains (arXiv, WikiHow, Wikipedia). It appears after only 10M training tokens ($+0.019$) and stays at the same level with more training ($+0.030$ at 40M tokens).

\paragraph{What changes.} Splitting the effect with \eqref{eq:decomp} shows where it comes from. ChatGPT text becomes easier ($\Delta_a = -0.024$ for both model sizes), while human text changes much less ($\Delta_h = +0.006$; for 1.4B, [+0.004, +0.007]). Fully synthetic text acts differently. After training on Cosmopedia, human text becomes much harder ($\Delta_h = +0.18$ for 410M and $+0.13$ for 1.4B). So our design separates two effects of generated data: getting used to LLM text (the 2025 web) and moving away from human text (pure synthetic data). The gap is the most reliable quantity here. The absolute BPB of both texts moves together between runs, by up to about 0.02 for two different 2021 crawls, so we compute the two parts against the mean of the two 2021 runs and treat them as an illustration. Our result also differs from \citet{russell2026aitoken}, who find that human loss grows when models are trained from scratch on AI text. The settings are different: they train from scratch with 20 or more tokens per parameter, while we briefly continue pretraining an existing model.

\paragraph{Not a genre effect.} The genre mix of the web did change between 2021 and 2025: for example, tutorials grew from 5.9\% to 8.8\% of tokens. But genre alone does not produce the effect. The 2021 web resampled to the 2025 genre mix gives no shift (share of the effect $R_{21} = -0.19$ on HC3 and $-0.09$ on M4). The 2025 web resampled to the 2021 genre mix keeps 70\% (HC3) and 78\% (M4) of the effect, with a lower interval bound of 0.52. So genre can explain at most about a third of the effect, and in the worst case about half (\cref{app:genre}).

\takeaway{Training on the 2025 web makes ChatGPT text more familiar to the model while human text stays almost unchanged. The effect holds for two model sizes, two seeds, and two evaluation sets, is many times larger than the noise, and is not explained by changes in genre.}

\begin{figure}[t]
\centering
\begin{minipage}[c]{0.37\linewidth}
\includegraphics[width=\linewidth]{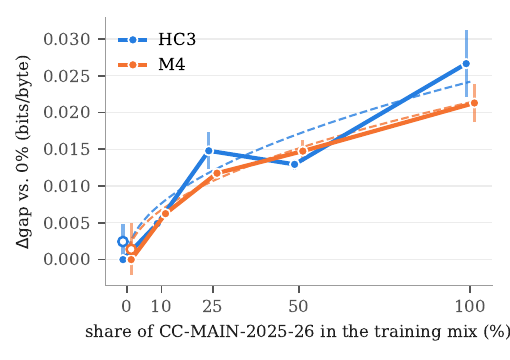}
\end{minipage}\hfill
\begin{minipage}[c]{0.59\linewidth}
\caption{\textbf{More 2025 web, larger effect.} \dgap{} relative to the 0\% point of the same seed (mean of 2 seeds; bars show the seeds). Hollow points: a second 2021 crawl (noise level). Dashed: $k\sqrt{p}$ fit.}
\label{fig:dose}
\end{minipage}
\end{figure}

\subsection{Dose-response}
\label{sec:dose}

If the effect comes from LLM text in the 2025 crawl, it should grow with the amount of 2025 data. We mix the 2021 and 2025 crawls at 0, 10, 25, 50, and 100\% and train 410M with two seeds (\cref{fig:dose}). Every point from 10\% upward is positive for both seeds and both evaluation sets, and at 100\% the effect reaches $+0.027$ (HC3) and $+0.021$ (M4). The curve is concave: a $\sqrt{p}$ fit describes the points better than a straight line (squared error 1.8 times lower on HC3 and about 40 times lower on M4), and 10\% of 2025 web already gives 18\% (HC3) and 30\% (M4) of the full effect. There is no threshold: even a small share of recent web text moves the model. The growth is clear in the mean and in the fit but not at every single point: on HC3 the 25\% point ($+0.015$) is slightly above the 50\% point ($+0.013$). At 10\% the effect is close to the noise; from 25\% it is clearly visible. This series uses only the 410M model.

\takeaway{The more 2025 web text the model sees, the stronger the effect, and the first few percent matter most. This concave shape is what we use to build the \meter.}

\subsection{\meter: estimating the AI share of a corpus}
\label{sec:meter}

\begin{figure}[t]
  \centering
  \includegraphics[width=0.9\linewidth]{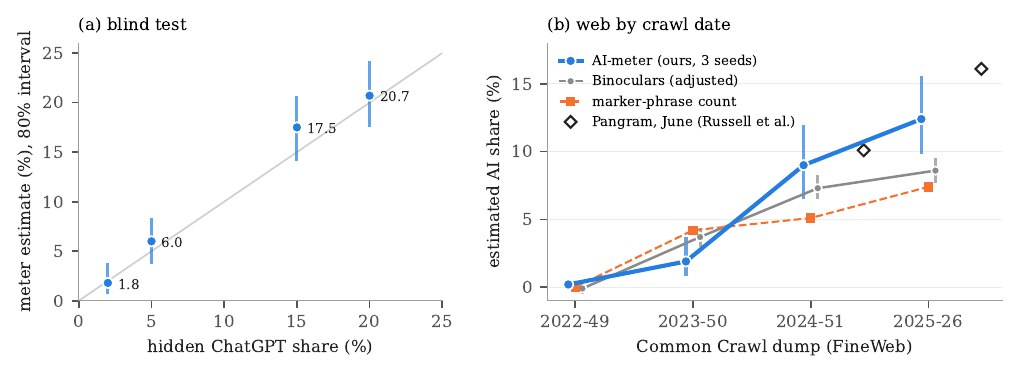}
  \caption{\textbf{(a) Blind test.} Estimate vs.\ hidden share (80\% intervals; grey: perfect estimate). \textbf{(b) Common Crawl by crawl date.} \meter{} (3 seeds), Binoculars (corrected share of documents), marker phrases, and Pangram \citep{russell2026aitoken}.}
  \label{fig:meter}
\end{figure}

\paragraph{Calibration.} With three seeds, adding 1, 3, 10, and 30\% of ChatGPT text to the 2021 web gives $\Delta$gap of $+0.0086$, $+0.0121$, $+0.0210$, and $+0.0391$ (mean of HC3 and M4). The curve is steep at small shares: 1\% of ChatGPT text already gives about 40\% of the effect of 10\%. This makes the meter most sensitive in the range that matters in practice.

\paragraph{Blind test.} We built four more mixtures whose shares were not used to build the curve (\cref{fig:meter}a). Hidden shares of 2, 5, 15, and 20\% are estimated as 1.8\% [0.7, 3.8], 6.0\% [3.7, 8.4], 17.5\% [14.1, 20.7], and 20.7\% [17.5, 24.2]. All four true values fall inside the 80\% intervals. Below about 3\% the meter separates ``almost none'' from ``a little'', but it does not give the exact share. These mixtures use the same UltraChat documents as the calibration. As a test on another generator, we mixed 5\% and 15\% of answers from Llama-3-70B-Instruct \citep{llama3,xu2024magpie} into the 2021 web (two seeds). The meter gives 8.8\% [5.2, 12.9] and 13.3\% [9.3, 17.6], both true values lie inside the 95\% intervals, and the error stays within a factor of 0.9 to 1.8 (\cref{app:xgen}).

\paragraph{Common Crawl over time.} Applied to FineWeb snapshots of Common Crawl, the meter gives 0.2\% [0.0, 0.6] for the end of 2022, 1.9\% [0.8, 3.7] for 2023, 9.0\% [6.5, 12.0] for 2024, and 12.4\% [9.8, 15.6] for mid-2025 (\cref{fig:meter}b). The 2022 crawl was collected when ChatGPT was released and acts as a natural control: as expected, it shows almost nothing. This also means that a newer crawl alone, with new topics and news, does not shift the model much. A single seed is not enough for one corpus: for 2024 the three seeds give 11.8, 3.7, and 12.1\%, so we always average over seeds.

\paragraph{Agreement with a detector.} Binoculars, run on the same crawls and corrected for its error rates, gives about 0\% for 2022, 3.5 to 4.3\% for 2023, 6.6 to 9.1\% for 2024, and 7.7 to 11.3\% for 2025, depending on the threshold. The two methods use different signals, yet they show the same rise and the same order of magnitude. Pangram, as reported by \citet{russell2026aitoken}, finds 10.1\% in June 2024 and 16.1\% in June 2025. Our 2024 value is close to theirs; for 2025 both the meter and Binoculars are lower. The three numbers are in different units: the meter measures a token share in gpt-3.5 equivalents, Binoculars a share of documents, and Pangram its own token labels. Large shares of Llama-3 text are read too low (15\% as 13.3\%), which may partly explain the lower 2025 value.

\paragraph{Against word counts.} The simplest detector-free alternative is to count typical LLM words, in the spirit of \citet{liang2024reviews}. A count of marker words such as ``delve'' or ``meticulous'' breaks down: it gives 29\% for 2023, 79\% for 2024, and 95\% for 2025, which is clearly wrong, because people also started to use these words \citep{yakura2024spoken}. A count of marker phrases (``it is important to note'') gives 4.2, 5.1, and 7.4\%, the same order as the meter. But such a count needs a hand-made list, cannot be checked with a blind test, and does not tell how the corpus changes a model. The meter does all three.

The same experiments give two side findings. A perplexity-based detector with a fixed threshold catches 9 to 12 percentage points more ChatGPT text when its scoring model was trained on the 2025 web, so detector thresholds do not transfer between model versions. The log-ratio of the two models' BPB alone separates ChatGPT from human answers with AUROC 0.89 to 0.92. And on human and ChatGPT answers that a 2021 model finds equally hard, the model trained on the 2025 web prefers the ChatGPT answer in 70 to 82\% of cases. Details are in \cref{app:side}.

\takeaway{Without a detector or per-document labels, the \meter{} recovers hidden shares of ChatGPT text in a blind test and shows the AI share of the web rising from about 0\% in 2022 to about 12\% in 2025, in line with Binoculars.}

\section{Conclusion}
\label{sec:conclusion}
A language model notices LLM text in its own training data. After continued pretraining on the 2025 web, ChatGPT text becomes clearly more familiar to the model, while human text barely changes. The effect is many times larger than the noise, holds for two model sizes, two seeds, and two evaluation sets, and is not explained by changes in genre. We turned this effect into a measuring tool, the \meter. It estimates the share of LLM text in a corpus without a detector and without per-document labels, recovers hidden shares in a blind test, and shows the AI share of Common Crawl rising from about 0\% in 2022 to about 12\% in 2025, in line with Binoculars.

\paragraph{Why it matters.} Today almost everything we know about the AI share of the web comes from detectors. Detectors must be trained or given a threshold, and their errors depend on the domain and the generator. The meter is a second, independent way to measure the share, based on a different signal. When two different methods agree, the estimate is easier to trust. The meter also measures exactly what makes the AI share important for training: how much a corpus will shift a model trained on it. It counts the effect of the documents on the model, not the number of flagged documents.

\paragraph{How it can be used.}
\begin{itemize}
  \item \textbf{Auditing data before training.} A short run of a small model, about 13 minutes on one A100, shows how much LLM text a new corpus contains, before compute is spent on a large model.
  \item \textbf{Controlling the share of synthetic data.} Work on model collapse shows that the outcome depends on the share of generated data. The meter makes it possible to measure this share in real data, not only to set it in experiments.
  \item \textbf{Monitoring the web over time.} The same recipe applied to each new Common Crawl snapshot gives a time series of the AI share, with the pre-ChatGPT web as the reference point.
  \item \textbf{Reading loss curves.} If validation data contain LLM text, a falling loss can partly reflect familiarity rather than a better model. $\Delta$gap shows whether such familiarity is present.
  \item \textbf{Checking detectors and filters.} The meter does not depend on a detector, so it can be used to check detectors and to compare data filters by how much they reduce the shift of the model.
\end{itemize}

\paragraph{Next steps.} Natural next steps are to calibrate the meter on text from other models, so that it measures more than gpt-3.5 equivalents, to test it with larger models and longer training, and to apply it to scientific text and other languages. We discuss the limitations of this study in \cref{app:limitations}.

\bibliography{references}
\bibliographystyle{iclr2027_conference}

\newpage
\appendix

\section{Limitations}
\label{app:limitations}
This work was done with limited compute: all models were trained on cloud GPUs through Google Colab. Some checks were therefore run at a reduced scale. Below we list what was tested and what remains for future work.

\paragraph{Units of the meter.} The \meter{} is calibrated with gpt-3.5 answers from UltraChat, so it reports a share in ChatGPT-text equivalents. Calibrating it with text from other and newer models needs a separate series of training runs for each generator. We tested one other generator, Llama-3-70B-Instruct, at 5\% and 15\% with two seeds. The estimates are off by a factor of 0.9 to 1.8, and the curve for this text is flatter than for ChatGPT, so small shares are read too high and large shares too low (\cref{app:xgen}). By our preregistered criterion this test narrowly misses ``transfers'' and is inconclusive. A full calibration per generator was beyond our compute, and this is a natural next step.

\paragraph{Blind test.} The hidden shares were built from the same source as the calibration. The test confirms that the calibration curve can be inverted reliably. We checked the transfer to other LLM text with one test on Llama-3 text (\cref{app:xgen}) and indirectly through the comparison with Binoculars on real crawls.

\paragraph{Scale.} We used models with 410M and 1.4B parameters and short continued pretraining (20M to 40M tokens). The dose-response series and the \meter{} use 410M. Tests with larger models and longer training were beyond our compute. In particular, when models are trained from scratch, human loss grows \citep{russell2026aitoken}, while in our regime it barely changes.

\paragraph{Number of runs.} An estimate from a single run varies noticeably, so we average every meter value over 2 to 3 seeds. More seeds would make the intervals narrower.

\paragraph{Differences between crawls.} Crawls from different years differ in more than their share of LLM text. In our genre control, changes in genre account for about 22 to 30\% of the effect (point estimate), and up to about half in the worst case given the intervals (\cref{app:genre}). We cannot rule out other differences that the WebOrganizer labels do not capture. If the part of the effect lost under resampling were caused by genre and not by LLM text, the meter would overestimate: scaling $\Delta$gap of the 2025 crawl by 0.70 or 0.52 gives 6.1\% or 3.1\% instead of 12.4\%. Two results speak against this reading: the 2021 web with the 2025 genre mix shows no shift ($R_{21} \le 0$), and Binoculars, which does not use our calibration, gives 7.7 to 11.3\% for 2025.

\paragraph{Human text shaped by LLMs.} The meter cannot tell LLM output from human text that was edited with an LLM or written in a ChatGPT-like style; both count toward the share. Plain vocabulary drift seems to matter much less: marker words give 95\% for 2025, while the meter gives 12.4\% (\cref{app:binoculars}).

\paragraph{Evaluation data.} Both sets of pairs are in English and contain gpt-3.5 answers from 2022 and 2023. Other languages and domains were not tested. On code written by coding agents, the effect did not appear (\cref{app:code}).

\section{Training and evaluation details}
\label{app:details}
\paragraph{Training recipe.} For 410M: AdamW ($\beta = 0.9, 0.95$), weight decay 0.1, learning rate $10^{-4}$, 100 warmup steps, then cosine decay to 10\% of the peak. Gradient clipping 1.0, bf16 autocast. Sequences have 1024 tokens (micro-batch 8, gradient accumulation 4), so each step sees 32{,}768 tokens. The main budget is 20M tokens (610 steps); the 40M runs use 1220 steps with the schedule stretched accordingly. For 1.4B the recipe is the same, but with 8-bit AdamW, a learning rate of one third of the Pythia peak ($2\times10^{-4}/3 \approx 6.7\times10^{-5}$), and 50 warmup steps. All runs start from the final deduped Pythia checkpoint. The order of training sequences is fixed by the seed, and runs with the second 1.4B seed also use other data shards of the same crawls.

\paragraph{Corpora.} Each training corpus is a stream of whole FineWeb documents from one crawl, cut into 1024-token sequences. Cosmopedia documents come from its web samples subset. UltraChat documents are assistant answers longer than 200 characters. Mixtures take whole documents from each source until the target share is reached.

\paragraph{Evaluation.} For each text we compute BPB as in \eqref{eq:bpb}, with an end-of-document token before the text. HC3 pairs: 300 each from open\_qa, wiki\_csai, and reddit\_eli5; answers shorter than 200 characters are removed and the rest are cut to 1500 characters. M4 pairs: 300 each from arXiv abstracts, WikiHow, and Wikipedia, with gpt-3.5-turbo answers.

\paragraph{Leakage check.} We count 13-grams of the evaluation texts that also occur in the training data. The share is at most 0.06\% for HC3 and 0.013\% for M4 in every training corpus, and it is not higher for the 2025 crawl than for the 2021 crawls.

\paragraph{Interval procedure.} The estimate has two sources of uncertainty: which pairs enter the evaluation, and the noise between training runs. We handle both in one procedure. For $b = 1,\dots,B$ ($B = 600$): (1) we draw pair indices $I_b$ from $\{1,\dots,n\}$ with replacement (paired bootstrap), using the same $I_b$ for the calibration points and for $C$; (2) on these pairs we recompute $d_k^{(b)}$ and $d^{(b)}$ and add run noise to each of them,
\begin{equation}
\varepsilon \sim \mathcal{N}\big(0,\ \sigma^2/S\big),
\label{eq:noise}
\end{equation}
where $S$ is the number of seeds behind the value and $\sigma = 0.003$ is the run-to-run standard deviation, taken from six runs on the 2021 web (0.0028 on HC3 and 0.0030 on M4, \cref{tab:app-genre}) and in line with the second 2021 crawl and the seed differences; (3) we rebuild the curve and compute $\hat p^{(b)}$ with \eqref{eq:invert}. The 80\% interval is given by the 10th and 90th percentiles of $\hat p^{(1)},\dots,\hat p^{(B)}$. For $\Delta$gap alone we report 95\% paired bootstrap intervals over pairs. As a stricter check, we use 95\% intervals and $\sigma = 0.0035$, the pooled standard deviation over seeds at the calibration points. The estimates become 9.0\% [4.5, 14.2] for 2024 and 12.4\% [7.5, 18.1] for 2025, and all four blind shares stay inside their intervals.

\paragraph{Compute.} All runs used Google Colab (A100 or L4). One 410M run on 20M tokens takes about 13 minutes on an A100. The four 1.4B runs of the main experiment took about 7 hours on an L4.

\section{Full déjà vu results}
\label{app:dejavu}
\Cref{tab:app-arms} gives the BPB of each run on HC3. \Cref{tab:app-traj} follows the 410M runs during training. The effect is already present after 10M tokens and is stable after that.

\begin{table}[h]
\centering\small
\caption{HC3 BPB for each training corpus. 410M: 40M tokens, seed 0. 1.4B: 20M tokens, seed 0. $\Delta$ values are relative to the mean of the two 2021 runs.}
\label{tab:app-arms}
\begin{tabular}{@{}llccccc@{}}
\toprule
Model & Corpus & Human & ChatGPT & Gap & $\Delta$gap & $\Delta_h$ / $\Delta_a$ \\
\midrule
410M & 2021 (a) & 0.9865 & 0.5951 & 0.3914 & & \\
 & 2021 (b) & 0.9800 & 0.5873 & 0.3927 & & \\
 & 2025 & 0.9895 & 0.5677 & 0.4218 & $+0.030$ & $+0.006$ / $-0.024$ \\
 & Cosmopedia & 1.1593 & 0.5872 & 0.5721 & $+0.180$ & $+0.176$ / $-0.004$ \\
\midrule
1.4B & 2021 (a) & 0.8708 & 0.5027 & 0.3681 & & \\
 & 2021 (b) & 0.8761 & 0.5004 & 0.3757 & & \\
 & 2025 & 0.8790 & 0.4778 & 0.4011 & $+0.029$ & $+0.006$ / $-0.024$ \\
 & Cosmopedia & 1.0016 & 0.4753 & 0.5263 & $+0.154$ & $+0.128$ / $-0.026$ \\
\bottomrule
\end{tabular}
\end{table}

\begin{table}[h]
\centering\small
\caption{410M on HC3 during training (40M-token run, seed 0). Noise: the difference between the two 2021 runs.}
\label{tab:app-traj}
\begin{tabular}{@{}lcccc@{}}
\toprule
Training tokens & 10M & 20M & 30M & 40M \\
\midrule
$\Delta$gap, 2025 web & $+0.019$ & $+0.022$ & $+0.031$ & $+0.030$ \\
Noise (2021 b $-$ a) & $+0.000$ & $+0.007$ & $-0.002$ & $+0.001$ \\
$\Delta$gap, Cosmopedia & $+0.137$ & $+0.165$ & $+0.177$ & $+0.180$ \\
\bottomrule
\end{tabular}
\end{table}

\paragraph{Second seed for 1.4B.} With seed 1 and other data shards, the 2025 run gives $\Delta$gap $= +0.034$ [0.033, 0.036] against the 2021 run of the same seed (ChatGPT $-0.025$, human $+0.010$), and Cosmopedia gives $+0.144$ (human $+0.123$, ChatGPT $-0.021$). The two 2021 runs with seeds 0 and 1 differ by only $+0.0004$ [$-0.0012$, $+0.0019$].

\paragraph{Log-ratio metric.} The mean of $\log(\mathrm{BPB}(h_i)/\mathrm{BPB}(a_i))$ does not depend on the overall loss level. Relative to the mean of the 2021 runs, the 2025 web gives $+0.048$ [0.045, 0.050] for 410M and $+0.057$ [0.054, 0.059] for 1.4B; the two 2021 runs differ by 0.003 to 0.005.

\paragraph{M4 by domain.} For 410M on 20M tokens (seed 0), the 2025 web gives $\Delta$gap of $+0.014$ on arXiv, $+0.023$ on WikiHow, and $+0.022$ on Wikipedia, all with 95\% intervals above zero.

\section{Genre control}
\label{app:genre}
\paragraph{Design.} We label pages from the 2021 and 2025 crawls (pools of about 60M tokens each, 84k and 78k documents) with the WebOrganizer topic and format classifiers \citep{wettig2025organize}, 24 classes each, so 576 topic and format cells. The genre mix did change: the total variation distance between the two years is 0.141 for format and 0.099 for topic. For example, Tutorial grew from 5.9 to 8.8\% of tokens, Knowledge Article from 5.2 to 8.1\%, and Product Page from 14.2 to 17.4\%, while Personal Blog fell from 14.2 to 9.3\%. We then resample pages so that the 2021 web has the 2025 mix (rw21) and the 2025 web has the 2021 mix (rw25). After resampling, the distance to the target mix is at most 0.014 for format, 0.015 for topic, and 0.033 for the joint cells. Each resampled corpus is trained with two seeds (410M, 20M tokens).

\paragraph{Criteria.} With $G$ the gap and $E = G(\text{web25}) - G(\text{web21})$, we define $R_{21} = (G(\text{rw21}) - G(\text{web21}))/E$, the share of the effect produced by genre alone, and $R_{25} = (G(\text{rw25}) - G(\text{web21}))/E$, the share that remains when the 2025 web has the 2021 genre mix. Before running the experiment we wrote down the criterion ``not a genre effect'' as $R_{21} \le 0.33$ and $R_{25} \ge 0.67$ on both evaluation sets.

\begin{table}[h]
\centering\small
\caption{Genre control (410M, 20M tokens). Gap in bits per byte. The 2021 row is the mean of six earlier runs. Intervals combine the bootstrap over pairs with run-to-run noise.}
\label{tab:app-genre}
\begin{tabular}{@{}lcc@{}}
\toprule
 & HC3 & M4 \\
\midrule
web21 (SD over 6 runs) & 0.3946 (0.0028) & 0.3463 (0.0030) \\
web25 & 0.4197 & 0.3655 \\
rw21, seeds 0 / 1 & 0.3909 / 0.3885 & 0.3472 / 0.3422 \\
rw25, seeds 0 / 1 & 0.4138 / 0.4106 & 0.3587 / 0.3637 \\
\midrule
$R_{21}$ (genre alone) & $-0.19$ [$-0.41$, $-0.01$] & $-0.09$ [$-0.38$, 0.16] \\
$R_{25}$ (effect kept) & 0.70 [0.52, 0.92] & 0.78 [0.52, 1.10] \\
\bottomrule
\end{tabular}
\end{table}

\paragraph{Result.} Both criteria hold for the point estimates (\cref{tab:app-genre}). The 2021 web with the 2025 genre mix does not move toward the 2025 web, and the 2025 web with the 2021 genre mix keeps most of the effect, with the same pattern as the full 2025 web: ChatGPT text becomes easier ($-0.017$ on HC3, $-0.013$ on M4), while human text stays the same ($+0.000$ and $+0.002$). The lower interval bound of 0.52 means that genre or topic may still explain up to about half of the effect in the worst case.

\section{Dose-response and \meter{} per seed}
\label{app:meter}
\begin{table}[h]
\centering\small
\caption{Dose-response, 410M, 20M tokens. $\Delta$gap relative to the 0\% point of the same seed (seed 0 / seed 1 / mean). The first row replaces the 2025 web by a second 2021 crawl (noise).}
\label{tab:app-dose}
\begin{tabular}{@{}lcc@{}}
\toprule
Share of 2025 web & HC3 & M4 \\
\midrule
0\% (second 2021 crawl) & $+0.0003$ / $+0.0046$ / $+0.0024$ & $-0.0019$ / $+0.0047$ / $+0.0014$ \\
10\% & $+0.0044$ / $+0.0054$ / $+0.0049$ & $+0.0062$ / $+0.0063$ / $+0.0063$ \\
25\% & $+0.0123$ / $+0.0173$ / $+0.0148$ & $+0.0115$ / $+0.0120$ / $+0.0117$ \\
50\% & $+0.0122$ / $+0.0137$ / $+0.0130$ & $+0.0133$ / $+0.0162$ / $+0.0148$ \\
100\% & $+0.0221$ / $+0.0312$ / $+0.0267$ & $+0.0187$ / $+0.0239$ / $+0.0213$ \\
\bottomrule
\end{tabular}
\end{table}

\paragraph{Shape of the dose curve.} A fit $\Delta\mathrm{gap} = k\sqrt{p}$ gives $k = 0.0242$ on HC3 and $0.0214$ on M4, with squared error $37.7\times10^{-6}$ and $1.5\times10^{-6}$ (fits on the mean of the two seeds, shares 10 to 100\%). A straight line through the origin gives squared error $67.5\times10^{-6}$ and $63.0\times10^{-6}$.

\begin{table}[h]
\centering\small
\caption{\meter{} per seed. Calibration: $\Delta$gap (mean of HC3 and M4). Estimates: share in \%, with the 80\% interval of the estimate over all available seeds. --: not run.}
\label{tab:app-meter}
\begin{tabular}{@{}lcccc@{}}
\toprule
 & Seed 0 & Seed 1 & Seed 2 & Estimate [80\%] \\
\midrule
Calibration 1\% & $+0.0108$ & $+0.0078$ & $+0.0071$ & $+0.0086$ (mean) \\
Calibration 3\% & $+0.0146$ & $+0.0083$ & $+0.0136$ & $+0.0121$ (mean) \\
Calibration 10\% & $+0.0219$ & $+0.0167$ & $+0.0244$ & $+0.0210$ (mean) \\
Calibration 30\% & $+0.0416$ & $+0.0341$ & $+0.0416$ & $+0.0391$ (mean) \\
\midrule
Blind 2\% & -- & 1.3 & 2.5 & 1.8 [0.7, 3.8] \\
Blind 5\% & 5.5 & 4.9 & 7.7 & 6.0 [3.7, 8.4] \\
Blind 15\% & -- & 15.5 & 19.6 & 17.5 [14.1, 20.7] \\
Blind 20\% & 22.4 & 14.1 & 26.7 & 20.7 [17.5, 24.2] \\
\midrule
CC-MAIN-2022-49 & 0.3 & 0.0 & 0.9 & 0.2 [0.0, 0.6] \\
CC-MAIN-2023-50 & 3.5 & 0.3 & 3.9 & 1.9 [0.8, 3.7] \\
CC-MAIN-2024-51 & 11.8 & 3.7 & 12.1 & 9.0 [6.5, 12.0] \\
CC-MAIN-2025-26 & 9.4 & 16.0 & 12.1 & 12.4 [9.8, 15.6] \\
\bottomrule
\end{tabular}
\end{table}

\paragraph{Notes.} The per-seed estimates use the 3-seed calibration curve. Seed 1 gives smaller $\Delta$gap than seeds 0 and 2 at 3, 10, and 30\%, which is one reason why single-seed estimates spread widely. For seeds 0 and 1, the 2025 value comes from the 100\% point of the dose series against its own 0\% point. The final estimate inverts the mean $\Delta$gap over seeds, so it is not the mean of the per-seed estimates. The 2021 reference run of seed 1 in the meter series has a gap 0.007 higher than the 2021 run of the same seed in the dose series (for seed 0 the two differ by 0.0003), which lowers every seed-1 value that uses it. With the dose-series reference for seed 1, the seed spread for 2024 narrows from 3.7 to 12.1\% to 7.2 to 10.2\%, the 2024 estimate stays at 9.0\%, and the 2025 estimate moves to 10.4\%. We keep the original reference, because this change was chosen after seeing the results.

\section{Cross-generator test}
\label{app:xgen}
\paragraph{Design.} The blind test uses the same UltraChat documents as the calibration. To test text from another model family, we mix answers of Llama-3-70B-Instruct \citep{llama3} from Magpie-Pro-300K-Filtered \citep{xu2024magpie} into the 2021 web at 5\% and 15\% of tokens (whole documents). These answers are long and use much markdown. We train 410M for 20M tokens with seeds 0 and 2 (seed 1 was not run), together with a fresh 2021 reference run for each seed, and read the shares with the ChatGPT calibration curve (3 seeds). Before the runs we wrote down the main measure, the ratio $k$ of estimate to true share averaged over the two mixtures, and the criteria: the meter transfers if both true shares lie inside the 80\% intervals and $k \in [0.7, 1.3]$; it underestimates if $k < 0.7$; it overestimates if $k > 1.3$ (each with a matching interval condition); otherwise the result is inconclusive. As a manipulation check, the BPB on 300 held-out Llama answers must fall with the share.

\paragraph{Results.} The manipulation check passes: BPB on held-out Llama answers falls by 0.099 at 5\% and 0.145 at 15\%. BPB on held-out UltraChat answers also falls (by 0.039 and 0.062), so Llama text also makes ChatGPT text more familiar. \Cref{tab:app-xgen} gives the meter readings. With the fresh reference (our main analysis), 5\% is read as 8.8\% and 15\% as 13.3\%. Both true shares lie inside the 95\% intervals, but the preregistered ``transfers'' criterion is narrowly missed: the 5\% share lies just below its 80\% interval (5.0 vs.\ 5.2), and the mean of $k$ over the two mixtures is just above 1.3. So by our criterion the result is inconclusive. Because a plain mean of $k$ lets an overestimate at 5\% and an underestimate at 15\% cancel, we also report the two points separately and the symmetric error factor $\max(\hat p/p,\, p/\hat p)$, which is 1.77 at 5\% and 1.13 at 15\% (geometric mean 1.41). For comparison, the in-distribution blind test reads 5\% as 6.0\% [3.7, 8.4] and 15\% as 17.5\% [14.1, 20.7]. At 15\% the Llama estimate is closer to the truth than the UltraChat one, and at 5\% its deviation is close to the width of the meter's own interval. The effect has the same sign and size on both evaluation sets ($\Delta$gap $+0.023$ and $+0.028$ on HC3, $+0.017$ and $+0.022$ on M4).

\begin{table}[h]
\centering
\caption{\meter{} on Llama-3-70B-Instruct text mixed into the 2021 web (410M, 20M tokens, seeds 0 and 2). Shares in \%. 95\% intervals use $\sigma = 0.0035$.}
\label{tab:app-xgen}
\small
\begin{tabular}{llccccc}
\toprule
True share & Reference & $\Delta$gap & Estimate [80\%] & 95\% interval & $k$ & Seed 0 / 2 \\
\midrule
5\% & fresh (main) & $+0.0198$ & 8.8 [5.2, 12.9] & [2.7, 16.3] & 1.77 & 7.7 / 10.1 \\
15\% & fresh (main) & $+0.0248$ & 13.3 [9.3, 17.6] & [6.2, 21.9] & 0.89 & 10.9 / 15.9 \\
5\% & earlier & $+0.0175$ & 6.8 [4.2, 10.1] & [2.5, 12.3] & 1.35 & 8.1 / 5.5 \\
15\% & earlier & $+0.0224$ & 11.2 [8.2, 14.3] & [5.7, 17.3] & 0.75 & 11.3 / 11.1 \\
\bottomrule
\end{tabular}
\end{table}

\paragraph{Reading.} The déjà vu effect is not specific to ChatGPT: text from another model family shifts the gap in the same direction and by a similar amount, and the meter keeps the order of magnitude and the order of the two shares, without a systematic underestimate. The shape differs. From 5\% to 15\% Llama text, $\Delta$gap grows by 0.005, while the ChatGPT curve predicts about 0.011. So the meter reads small shares of this text too high and large shares too low, and one correction factor does not describe both. The two reference runs of seed 2 differ by 0.005, which is the same order as the difference between the 5\% and 15\% mixtures, so the shape is a preliminary finding with two seeds. Seeds 0 and 2 also give a larger $\Delta$gap than seed 1 on the calibration mixtures (\cref{tab:app-meter}). Read with a curve built from seeds 0 and 2 only, the estimates become 6.9\% for 5\% and 11.4\% for 15\% (symmetric error factors 1.38 and 1.32): the overestimate at 5\% shrinks and the underestimate at 15\% grows, so the conclusion does not change. For real crawls, which contain text from many models, the meter values should be read as ChatGPT-text equivalents.

\section{Comparison with Binoculars and marker baselines}
\label{app:binoculars}
\paragraph{Binoculars setup.} We follow \citet{hans2024binoculars}: Falcon-7B as observer and Falcon-7B-instruct as performer, the first 512 tokens of each document, and the score formula and thresholds of the authors' code (a low false positive rate threshold and an accuracy threshold). We add our own threshold at 1\% false positive rate on the 2021 web. We score 2000 documents per crawl, 1000 UltraChat answers, and all HC3 and M4 texts.

\paragraph{Sanity checks.} On HC3, Binoculars flags 99.9\% of ChatGPT answers but also 7.6\% (low-FPR threshold) and 19.4\% (accuracy threshold) of human answers. On M4 it flags 75.9\% and 88.3\% of ChatGPT answers and 0.2\% and 2.0\% of human answers. On UltraChat it flags 90.7\% and 94.2\%, and on the 2021 web 0.8\% and 3.8\%.

\begin{table}[h]
\centering\small
\caption{Share of AI text by crawl (\%). Binoculars: share of documents, corrected as $(\text{flagged} - \mathrm{FPR}_{21})/(\mathrm{TPR} - \mathrm{FPR}_{21})$ with TPR from UltraChat; brackets are 80\% bootstrap intervals. Raw: flagged share before correction (low-FPR / accuracy threshold).}
\label{tab:app-bino}
\begin{tabular}{@{}lccccc@{}}
\toprule
Crawl & Raw flagged & Low-FPR & Accuracy & Own 1\% FPR & \meter \\
\midrule
2022-49 & 0.6 / 3.7 & $-0.2$ [$-0.6$, 0.2] & $-0.1$ [$-1.1$, 0.8] & $-0.1$ [$-0.5$, 0.3] & 0.2 [0.0, 0.6] \\
2023-50 & 3.9 / 7.6 & 3.5 [2.8, 4.2] & 4.3 [3.2, 5.3] & 3.7 [3.0, 4.4] & 1.9 [0.8, 3.7] \\
2024-51 & 6.7 / 12.0 & 6.6 [5.7, 7.5] & 9.1 [7.9, 10.2] & 7.3 [6.5, 8.3] & 9.0 [6.5, 12.0] \\
2025-26 & 7.7 / 14.1 & 7.7 [6.8, 8.5] & 11.3 [10.2, 12.5] & 8.6 [7.7, 9.5] & 12.4 [9.8, 15.6] \\
\bottomrule
\end{tabular}
\end{table}

\paragraph{Marker baselines.} On 5000 documents per crawl we count 30 marker words (for example delve, intricate, meticulous, tapestry, pivotal, multifaceted) and 5 marker phrases (``it is important to note'', ``in conclusion'', ``as an AI language model'', ``overall,'' and a variant). The rate per million words is turned into a share by linear mixing between the 2021 web (0\%) and UltraChat (100\%). Marker words give $-0.6$, 29, 79, and 95\% for 2022 to 2025, which is clearly wrong because human writing also adopted these words. Marker phrases give 0.0, 4.2, 5.1, and 7.4\%, the same order as the meter and Binoculars.

\section{Boundary condition and future work}
\label{app:code}
\paragraph{Agent-written code.} We tested whether the effect also appears for code written by coding agents. Before the experiment we wrote down the main metric and a go/no-go criterion. We mixed 10\% and 30\% of agent-written code (code changes made by an AI coding agent, 7.1M tokens) into code from before 2022 and trained 410M for 20M tokens with one seed. The evaluation used fresh human code and fresh agent code from 2025 and 2026, and older code. The main metric, the change of the human minus agent gap for 30\% agent code, was $-0.005$ [$-0.016$, $+0.005$], and $+0.000$ [$-0.008$, $+0.009$] for 10\%, against a noise level of 0.002. By our criterion this is a no-go. Agent code in training lowered the BPB of fresh code by about 0.05, but equally for agent code ($-0.049$) and human code ($-0.051$), while old code barely changed ($-0.006$). So agent code teaches the model modern code (new libraries and APIs) rather than a recognizable agent style. The test has limits: one seed, agent training code from one agent while most evaluation code came from other agents, and fresh human code may itself contain unlabeled AI help. We read this as a boundary condition: the effect appears where generated text has a distinct style, as ChatGPT prose has.

\paragraph{Future work.} Natural next steps are: calibrating the meter with text from several generators to measure shares per generator; repeating the main experiment with larger models and longer training; and using the same signal for data filtering, by removing the documents that shift the model most toward LLM text and checking whether the shift disappears.

\section{Composition vs.\ habituation}
\label{app:composition}
A held-out loss can fall for two reasons when AI text is present. Let $q$ be the share of AI text in a mixed test set. \emph{Composition:} for one and the same model, the mixed loss is lower by $q \cdot \mathrm{gap}$ simply because AI text is easier, without any training. \emph{Habituation:} a model trained on the 2025 web changes its loss on the same mixed test by $(1-q)\,\Delta_h + q\,\Delta_a$. With the 410M numbers (40M tokens: gap of the 2021 runs 0.392, $\Delta_h = +0.0063$, $\Delta_a = -0.0235$), habituation changes sign at $q^\ast = \Delta_h/(\Delta_h - \Delta_a) \approx 0.21$.

\begin{table}[h]
\centering\small
\caption{Change of a mixed held-out loss (bits per byte) at AI shares reported by \citet{russell2026aitoken}, using the 410M numbers.}
\label{tab:app-comp}
\begin{tabular}{@{}lccc@{}}
\toprule
AI share $q$ in test & 10.1\% & 16.1\% & 27.5\% \\
\midrule
Composition, $-q\cdot\mathrm{gap}$ & $-0.040$ & $-0.063$ & $-0.108$ \\
Habituation, $(1-q)\Delta_h + q\Delta_a$ & $+0.003$ & $+0.002$ & $-0.002$ \\
\bottomrule
\end{tabular}
\end{table}

At realistic shares, the composition effect is more than ten times larger than habituation (\cref{tab:app-comp}). This agrees with \citet{hofmann2026dejavu}, where most of the drop also comes from the test set. It also shows why we measure on pairs: a mixed held-out loss mostly reflects how much AI text is in the test set, while the paired gap isolates how training changed the model.

\section{Side findings}
\label{app:side}
\paragraph{Detector thresholds drift with the scoring model.} We build a simple perplexity detector (low BPB means AI) with a threshold set at 1\% false positive rate on HC3 human answers using the model trained on the 2021 web. With the same threshold, the model trained on the 2025 web catches 9.4 [7.7, 11.3] percentage points more ChatGPT answers for 410M and 11.8 [9.9, 13.9] for 1.4B, while its false positive rate changes by only $+0.1$. Training on synthetic text breaks the calibration in the other direction: at a 5\% threshold its false positive rate falls to 1.6\%. A detector threshold should therefore not be reused across versions of the scoring model. The difference $\log(\mathrm{BPB}_{\text{2021 model}}/\mathrm{BPB}_{\text{2025 model}})$ alone separates ChatGPT from human answers with AUROC 0.89 (410M) and 0.92 (1.4B), against 0.58 to 0.61 for two 2021 models.

\paragraph{Preference on near ties.} We match human and ChatGPT answers (from different questions) that the model trained on the 2021 web finds equally hard: their BPB differs by less than 0.01. On these matched pairs, the model trained on the 2025 web gives the lower BPB to the ChatGPT answer in 70 to 77\% of cases for 410M and 77 to 82\% for 1.4B. When the second model is another 2021 model, the rate is 52\% (410M) and 57\% (1.4B); after Cosmopedia it is 93\% and 96\%. So familiarity turns directly into a preference for ChatGPT text where the model was undecided.

\section{Use of LLM assistants}
\label{app:llm}
We used LLM assistants as tools throughout this project, for example to write and debug training and analysis code and to help draft and edit the text. The research direction, the research question, and the choice of ideas and experiments came from the authors, who also ran all experiments, interpreted the results, and checked all reported numbers against the result files and all references against the original papers. The authors take full responsibility for the content of this paper.

\end{document}

%% file: math_commands.tex
\usepackage{amsmath,amsfonts,bm}

\def\eqref#1{equation~\ref{#1}}

\def\1{\bm{1}}

\DeclareMathAlphabet{\mathsfit}{\encodingdefault}{\sfdefault}{m}{sl}
\SetMathAlphabet{\mathsfit}{bold}{\encodingdefault}{\sfdefault}{bx}{n}













%% file: main.bbl
\begin{thebibliography}{40}
\providecommand{\natexlab}[1]{#1}
\providecommand{\url}[1]{\texttt{#1}}
\expandafter\ifx\csname urlstyle\endcsname\relax
  \providecommand{\doi}[1]{doi: #1}\else
  \providecommand{\doi}{doi: \begingroup \urlstyle{rm}\Url}\fi

\bibitem[Alemohammad et~al.(2024)Alemohammad, Casco-Rodriguez, Luzi, Humayun,
  Babaei, LeJeune, Siahkoohi, and Baraniuk]{alemohammad2024mad}
Sina Alemohammad, Josue Casco-Rodriguez, Lorenzo Luzi, Ahmed~Imtiaz Humayun,
  Hossein Babaei, Daniel LeJeune, Ali Siahkoohi, and Richard~G. Baraniuk.
\newblock Self-consuming generative models go {MAD}.
\newblock In \emph{International Conference on Learning Representations
  (ICLR)}, 2024.

\bibitem[Ben~Allal et~al.(2024)Ben~Allal, Lozhkov, Penedo, Wolf, and von
  Werra]{benallal2024cosmopedia}
Loubna Ben~Allal, Anton Lozhkov, Guilherme Penedo, Thomas Wolf, and Leandro von
  Werra.
\newblock Cosmopedia: how to create large-scale synthetic data for
  pre-training.
\newblock Hugging Face blog, \url{https://huggingface.co/blog/cosmopedia},
  2024.

\bibitem[Bertrand et~al.(2023)Bertrand, Bose, Duplessis, Jiralerspong, and
  Gidel]{bertrand2023stability}
Quentin Bertrand, Avishek~Joey Bose, Alexandre Duplessis, Marco Jiralerspong,
  and Gauthier Gidel.
\newblock On the stability of iterative retraining of generative models on
  their own data.
\newblock \emph{arXiv preprint arXiv:2310.00429}, 2023.

\bibitem[Biderman et~al.(2023)Biderman, Schoelkopf, Anthony, Bradley, O'Brien,
  Hallahan, Khan, Purohit, Prashanth, Raff, Skowron, Sutawika, and van~der
  Wal]{biderman2023pythia}
Stella Biderman, Hailey Schoelkopf, Quentin Anthony, Herbie Bradley, Kyle
  O'Brien, Eric Hallahan, Mohammad~Aflah Khan, Shivanshu Purohit, USVSN~Sai
  Prashanth, Edward Raff, Aviya Skowron, Lintang Sutawika, and Oskar van~der
  Wal.
\newblock Pythia: A suite for analyzing large language models across training
  and scaling.
\newblock \emph{arXiv preprint arXiv:2304.01373}, 2023.

\bibitem[Briesch et~al.(2023)Briesch, Sobania, and
  Rothlauf]{briesch2023selfconsuming}
Martin Briesch, Dominik Sobania, and Franz Rothlauf.
\newblock Large language models suffer from their own output: An analysis of
  the self-consuming training loop.
\newblock \emph{arXiv preprint arXiv:2311.16822}, 2023.

\bibitem[Carlini et~al.(2021)Carlini, Tramer, Wallace, Jagielski, Herbert-Voss,
  Lee, Roberts, Brown, Song, Erlingsson, Oprea, and
  Raffel]{carlini2021extracting}
Nicholas Carlini, Florian Tramer, Eric Wallace, Matthew Jagielski, Ariel
  Herbert-Voss, Katherine Lee, Adam Roberts, Tom Brown, Dawn Song, Ulfar
  Erlingsson, Alina Oprea, and Colin Raffel.
\newblock Extracting training data from large language models.
\newblock In \emph{USENIX Security Symposium}, 2021.

\bibitem[Dai et~al.(2023)Dai, Zhou, Pang, Liu, Hu, Liu, Zhang, Wang, and
  Xu]{dai2023sourcebias}
Sunhao Dai, Yuqi Zhou, Liang Pang, Weihao Liu, Xiaolin Hu, Yong Liu, Xiao
  Zhang, Gang Wang, and Jun Xu.
\newblock Neural retrievers are biased towards {LLM}-generated content.
\newblock \emph{arXiv preprint arXiv:2310.20501}, 2023.

\bibitem[Ding et~al.(2023)Ding, Chen, Xu, Qin, Zheng, Hu, Liu, Sun, and
  Zhou]{ding2023ultrachat}
Ning Ding, Yulin Chen, Bokai Xu, Yujia Qin, Zhi Zheng, Shengding Hu, Zhiyuan
  Liu, Maosong Sun, and Bowen Zhou.
\newblock Enhancing chat language models by scaling high-quality instructional
  conversations.
\newblock \emph{arXiv preprint arXiv:2305.14233}, 2023.

\bibitem[Dohmatob et~al.(2024)Dohmatob, Feng, Yang, Charton, and
  Kempe]{dohmatob2024tails}
Elvis Dohmatob, Yunzhen Feng, Pu~Yang, Francois Charton, and Julia Kempe.
\newblock A tale of tails: Model collapse as a change of scaling laws.
\newblock \emph{arXiv preprint arXiv:2402.07043}, 2024.

\bibitem[Drayson et~al.(2025)Drayson, Yilmaz, and Lampos]{drayson2025mgt}
George Drayson, Emine Yilmaz, and Vasileios Lampos.
\newblock Machine-generated text detection prevents language model collapse.
\newblock \emph{arXiv preprint arXiv:2502.15654}, 2025.

\bibitem[Emi \& Spero(2024)Emi and Spero]{emi2024pangram}
Bradley Emi and Max Spero.
\newblock Technical report on the {Pangram} {AI}-generated text classifier.
\newblock \emph{arXiv preprint arXiv:2402.14873}, 2024.

\bibitem[Gerstgrasser et~al.(2024)Gerstgrasser, Schaeffer, Dey, Rafailov,
  Sleight, Hughes, Korbak, Agrawal, Pai, Gromov, Roberts, Yang, Donoho, and
  Koyejo]{gerstgrasser2024collapse}
Matthias Gerstgrasser, Rylan Schaeffer, Apratim Dey, Rafael Rafailov, Henry
  Sleight, John Hughes, Tomasz Korbak, Rajashree Agrawal, Dhruv Pai, Andrey
  Gromov, Daniel~A. Roberts, Diyi Yang, David~L. Donoho, and Sanmi Koyejo.
\newblock Is model collapse inevitable? breaking the curse of recursion by
  accumulating real and synthetic data.
\newblock \emph{arXiv preprint arXiv:2404.01413}, 2024.

\bibitem[Guo et~al.(2023{\natexlab{a}})Guo, Zhang, Wang, Jiang, Nie, Ding, Yue,
  and Wu]{guo2023hc3}
Biyang Guo, Xin Zhang, Ziyuan Wang, Minqi Jiang, Jinran Nie, Yuxuan Ding,
  Jianwei Yue, and Yupeng Wu.
\newblock How close is {ChatGPT} to human experts? comparison corpus,
  evaluation, and detection.
\newblock \emph{arXiv preprint arXiv:2301.07597}, 2023{\natexlab{a}}.

\bibitem[Guo et~al.(2023{\natexlab{b}})Guo, Shang, Vazirgiannis, and
  Clavel]{guo2023diversity}
Yanzhu Guo, Guokan Shang, Michalis Vazirgiannis, and Chlo{\'e} Clavel.
\newblock The curious decline of linguistic diversity: Training language models
  on synthetic text.
\newblock \emph{arXiv preprint arXiv:2311.09807}, 2023{\natexlab{b}}.

\bibitem[Hans et~al.(2024)Hans, Schwarzschild, Cherepanova, Kazemi, Saha,
  Goldblum, Geiping, and Goldstein]{hans2024binoculars}
Abhimanyu Hans, Avi Schwarzschild, Valeriia Cherepanova, Hamid Kazemi,
  Aniruddha Saha, Micah Goldblum, Jonas Geiping, and Tom Goldstein.
\newblock Spotting {LLMs} with {Binoculars}: Zero-shot detection of
  machine-generated text.
\newblock \emph{arXiv preprint arXiv:2401.12070}, 2024.

\bibitem[Hayase et~al.(2024)Hayase, Liu, Choi, Oh, and Smith]{hayase2024dmi}
Jonathan Hayase, Alisa Liu, Yejin Choi, Sewoong Oh, and Noah~A. Smith.
\newblock Data mixture inference: What do {BPE} tokenizers reveal about their
  training data?
\newblock \emph{arXiv preprint arXiv:2407.16607}, 2024.

\bibitem[He et~al.(2026)He, Ardi, Govindan, and Madhyastha]{he2026degentweb}
Sichang~Steven He, Calvin Ardi, Ramesh Govindan, and Harsha~V. Madhyastha.
\newblock {DeGenTWeb}: A first look at {MGT}-dominant websites.
\newblock \emph{arXiv preprint arXiv:2605.00087}, 2026.

\bibitem[Hofmann(2026)]{hofmann2026dejavu}
Martin Hofmann.
\newblock D{\'e}j{\`a} vu in the loss curve? model-generated material in
  evaluation data and the fall of pretraining loss.
\newblock \emph{arXiv preprint arXiv:2612.10008}, 2026.

\bibitem[Kazdan et~al.(2024)Kazdan, Schaeffer, Dey, Gerstgrasser, Rafailov,
  Donoho, and Koyejo]{kazdan2024collapse}
Joshua Kazdan, Rylan Schaeffer, Apratim Dey, Matthias Gerstgrasser, Rafael
  Rafailov, David~L. Donoho, and Sanmi Koyejo.
\newblock Collapse or thrive? perils and promises of synthetic data in a
  self-generating world.
\newblock \emph{arXiv preprint arXiv:2410.16713}, 2024.

\bibitem[Liang et~al.(2023)Liang, Yuksekgonul, Mao, Wu, and
  Zou]{liang2023biased}
Weixin Liang, Mert Yuksekgonul, Yining Mao, Eric Wu, and James Zou.
\newblock {GPT} detectors are biased against non-native {English} writers.
\newblock \emph{Patterns}, 4\penalty0 (7):\penalty0 100779, 2023.

\bibitem[Liang et~al.(2024)Liang, Izzo, Zhang, Lepp, Cao, Zhao, Chen, Ye, Liu,
  Huang, McFarland, and Zou]{liang2024reviews}
Weixin Liang, Zachary Izzo, Yaohui Zhang, Haley Lepp, Hancheng Cao, Xuandong
  Zhao, Lingjiao Chen, Haotian Ye, Sheng Liu, Zhi Huang, Daniel~A. McFarland,
  and James~Y. Zou.
\newblock Monitoring {AI}-modified content at scale: A case study on the impact
  of {ChatGPT} on {AI} conference peer reviews.
\newblock \emph{arXiv preprint arXiv:2403.07183}, 2024.

\bibitem[Liang et~al.(2025)Liang, Zhang, Codreanu, Wang, Cao, and
  Zou]{liang2025society}
Weixin Liang, Yaohui Zhang, Mihai Codreanu, Jiayu Wang, Hancheng Cao, and James
  Zou.
\newblock The widespread adoption of large language model-assisted writing
  across society.
\newblock \emph{arXiv preprint arXiv:2502.09747}, 2025.

\bibitem[{Llama Team, AI @ Meta}(2024)]{llama3}
{Llama Team, AI @ Meta}.
\newblock The {Llama} 3 herd of models.
\newblock \emph{arXiv preprint arXiv:2407.21783}, 2024.

\bibitem[Longpre et~al.(2024)Longpre, Mahari, Lee, et~al.]{longpre2024consent}
Shayne Longpre, Robert Mahari, Ariel Lee, et~al.
\newblock Consent in crisis: The rapid decline of the {AI} data commons.
\newblock \emph{arXiv preprint arXiv:2407.14933}, 2024.

\bibitem[Luo et~al.(2026)Luo, Cui, Zhao, Shang, Liu, Bi, Li, and
  Shen]{luo2026llmsurgeon}
Yaxin Luo, Jiacheng Cui, Xiaohan Zhao, Xinyi Shang, Jiacheng Liu, Xinyue Bi,
  Zhaoyi Li, and Zhiqiang Shen.
\newblock {LLMSurgeon}: Diagnosing data mixture of large language models.
\newblock \emph{arXiv preprint arXiv:2605.30348}, 2026.

\bibitem[Mireshghallah et~al.(2023)Mireshghallah, Mattern, Gao, Shokri, and
  Berg-Kirkpatrick]{mireshghallah2023smaller}
Niloofar Mireshghallah, Justus Mattern, Sicun Gao, Reza Shokri, and Taylor
  Berg-Kirkpatrick.
\newblock Smaller language models are better black-box machine-generated text
  detectors.
\newblock \emph{arXiv preprint arXiv:2305.09859}, 2023.

\bibitem[Myakala et~al.(2026)Myakala, Namburi, Jayaramu, and
  Thomas]{myakala2026synthsentry}
Praveen~Kumar Myakala, Ravichandra Namburi, Sowmya~Keragodu Jayaramu, and
  Sooraj~George Thomas.
\newblock {SynthSentry}: Detecting synthetic data contamination in language
  model training data.
\newblock \emph{arXiv preprint arXiv:2609.12353}, 2026.

\bibitem[Penedo et~al.(2024)Penedo, Kydl{\'\i}{\v{c}}ek, Ben~Allal, Lozhkov,
  Mitchell, Raffel, Von~Werra, and Wolf]{penedo2024fineweb}
Guilherme Penedo, Hynek Kydl{\'\i}{\v{c}}ek, Loubna Ben~Allal, Anton Lozhkov,
  Margaret Mitchell, Colin Raffel, Leandro Von~Werra, and Thomas Wolf.
\newblock The {FineWeb} datasets: Decanting the web for the finest text data at
  scale.
\newblock \emph{arXiv preprint arXiv:2406.17557}, 2024.

\bibitem[Russell et~al.(2026)Russell, Glickenhaus, Thai, Wieting, Iyyer, Spero,
  and Emi]{russell2026aitoken}
Jenna Russell, Ben Glickenhaus, Katherine Thai, John Wieting, Mohit Iyyer, Max
  Spero, and Bradley Emi.
\newblock How much is an {AI} token worth? scaling laws for wild {AI}-generated
  web text.
\newblock \emph{arXiv preprint arXiv:2609.40295}, 2026.

\bibitem[Seddik et~al.(2024)Seddik, Chen, Hayou, Youssef, and
  Debbah]{seddik2024howbad}
Mohamed El~Amine Seddik, Suei-Wen Chen, Soufiane Hayou, Pierre Youssef, and
  Merouane Debbah.
\newblock How bad is training on synthetic data? a statistical analysis of
  language model collapse.
\newblock \emph{arXiv preprint arXiv:2404.05090}, 2024.

\bibitem[Shi et~al.(2023)Shi, Ajith, Xia, Huang, Liu, Blevins, Chen, and
  Zettlemoyer]{shi2023mink}
Weijia Shi, Anirudh Ajith, Mengzhou Xia, Yangsibo Huang, Daogao Liu, Terra
  Blevins, Danqi Chen, and Luke Zettlemoyer.
\newblock Detecting pretraining data from large language models.
\newblock \emph{arXiv preprint arXiv:2310.16789}, 2023.

\bibitem[Shumailov et~al.(2024)Shumailov, Shumaylov, Zhao, Papernot, Anderson,
  and Gal]{shumailov2024collapse}
Ilia Shumailov, Zakhar Shumaylov, Yiren Zhao, Nicolas Papernot, Ross Anderson,
  and Yarin Gal.
\newblock {AI} models collapse when trained on recursively generated data.
\newblock \emph{Nature}, 631:\penalty0 755--759, 2024.

\bibitem[Villalobos et~al.(2022)Villalobos, Ho, Sevilla, Besiroglu, Heim, and
  Hobbhahn]{villalobos2022rundata}
Pablo Villalobos, Anson Ho, Jaime Sevilla, Tamay Besiroglu, Lennart Heim, and
  Marius Hobbhahn.
\newblock Will we run out of data? limits of {LLM} scaling based on
  human-generated data.
\newblock \emph{arXiv preprint arXiv:2211.04325}, 2022.

\bibitem[Visokay et~al.(2026)Visokay, Pan, Griston, Iasakova, Nepf, Peskoff,
  Sinha, Sun, Thiara, Wang, Wu, Yan, and McCormick]{visokay2026uneven}
Adam Visokay, Soumyakanti Pan, Molly Griston, Polina Iasakova, Mark Nepf, Denis
  Peskoff, Riya Sinha, Jikai Sun, Isabelle Thiara, Letao Wang, Yiwei Wu, Lauren
  Yan, and Tyler~H. McCormick.
\newblock The uneven rise of {AI}-generated web content.
\newblock \emph{arXiv preprint arXiv:2610.36631}, 2026.

\bibitem[Wang et~al.(2024)Wang, Mansurov, Ivanov, Su, Shelmanov, Tsvigun,
  Whitehouse, Afzal, Mahmoud, Sasaki, Arnold, Aji, Habash, Gurevych, and
  Nakov]{wang2024m4}
Yuxia Wang, Jonibek Mansurov, Petar Ivanov, Jinyan Su, Artem Shelmanov, Akim
  Tsvigun, Chenxi Whitehouse, Osama~Mohammed Afzal, Tarek Mahmoud, Toru Sasaki,
  Thomas Arnold, Alham~Fikri Aji, Nizar Habash, Iryna Gurevych, and Preslav
  Nakov.
\newblock {M4}: Multi-generator, multi-domain, and multi-lingual black-box
  machine-generated text detection.
\newblock In \emph{Proceedings of EACL}, 2024.

\bibitem[Wataoka et~al.(2024)Wataoka, Takahashi, and Ri]{wataoka2024selfpref}
Koki Wataoka, Tsubasa Takahashi, and Ryokan Ri.
\newblock Self-preference bias in {LLM}-as-a-judge.
\newblock \emph{arXiv preprint arXiv:2410.21819}, 2024.

\bibitem[Wettig et~al.(2025)Wettig, Lo, Min, Hajishirzi, Chen, and
  Soldaini]{wettig2025organize}
Alexander Wettig, Kyle Lo, Sewon Min, Hannaneh Hajishirzi, Danqi Chen, and Luca
  Soldaini.
\newblock Organize the web: Constructing domains enhances pre-training data
  curation.
\newblock \emph{arXiv preprint arXiv:2502.10341}, 2025.

\bibitem[Xu et~al.(2024)Xu, Jiang, Niu, Deng, Poovendran, Choi, and
  Lin]{xu2024magpie}
Zhangchen Xu, Fengqing Jiang, Luyao Niu, Yuntian Deng, Radha Poovendran, Yejin
  Choi, and Bill~Yuchen Lin.
\newblock Magpie: Alignment data synthesis from scratch by prompting aligned
  {LLMs} with nothing.
\newblock \emph{arXiv preprint arXiv:2406.08464}, 2024.

\bibitem[Yakura et~al.(2024)Yakura, Lopez-Lopez, Brinkmann, de~la Serna,
  Kirfel, Gupta, Soraperra, Eisenmann, Wulff, and Rahwan]{yakura2024spoken}
Hiromu Yakura, Ezequiel Lopez-Lopez, Levin Brinkmann, Ignacio de~la Serna, Lara
  Kirfel, Prateek Gupta, Ivan Soraperra, Thomas~F. Eisenmann, Dirk~U. Wulff,
  and Iyad Rahwan.
\newblock Empirical evidence of large language model's influence on human
  spoken communication.
\newblock \emph{arXiv preprint arXiv:2409.01754}, 2024.

\bibitem[Yang et~al.(2023)Yang, Chiang, Zheng, Gonzalez, and
  Stoica]{yang2023rephrased}
Shuo Yang, Wei-Lin Chiang, Lianmin Zheng, Joseph~E. Gonzalez, and Ion Stoica.
\newblock Rethinking benchmark and contamination for language models with
  rephrased samples.
\newblock \emph{arXiv preprint arXiv:2311.04850}, 2023.

\end{thebibliography}
